\pdfoutput=1
\documentclass[letterpaper, 10 pt, conference]{ieeeconf}
\IEEEoverridecommandlockouts
\usepackage{amsmath}
\usepackage{amssymb}
\usepackage{graphicx}
\usepackage{float}
\usepackage{booktabs}
\usepackage{multirow}
\usepackage{xcolor}
\usepackage{cite}
\usepackage[hidelinks]{hyperref}

\title{\LARGE \bf
\textsc{LangSteer}: Inference-Time Steering of Generative Policies \\ with Language-Derived Value Maps
}

\author{Michal Lewkowicz, Aryan Naveen, Nick Walker, Nicholas Roy, and Andreea Bobu%
\thanks{This research was supported in part by the National Science Foundation
Graduate Research Fellowship Program under Grant No.~2141064, and in part
by PEGATRON Corporation under the 2026--2030 MIT-PEGATRON Prometheus Research
Collaboration Program. Any opinions, findings, and conclusions or recommendations
expressed in this material are those of the author(s) and do not necessarily
reflect the views of the National Science Foundation or the other sponsors
acknowledged in this work.}%
\thanks{The authors are with the Computer Science and Artificial Intelligence
Laboratory (CSAIL), Massachusetts Institute of Technology, Cambridge, MA, USA.
Corresponding author: {\tt\small michal01@mit.edu}}%
}

\begin{document}
\maketitle
\thispagestyle{empty}
\pagestyle{empty}

\begin{abstract}

A robot helping a person in unstructured environments must adapt the same skill to many situations to align with the person's directed preference. Natural language is an intuitive interface for this kind of guidance, yet the dominant approach to language-conditioned manipulation fuses semantic interpretation with motion generation into a single learned model. Such a model must cover a combinatorial space of scene constraints and phrasings, and adapting to new situations or wordings typically requires retraining or fine-tuning the policy. Our key insight is that semantic task specification and low-level motion generation should be decoupled, so that resolving an instruction against the scene happens outside the policy and does not compromise action generation. We introduce \textsc{LangSteer}, an inference-time steering framework that uses a vision-language model to convert each instruction into a set of value maps over the 3D scene, and injects gradients of those maps into the policy's denoising loop. On CALVIN, across both $\pi_{0.5}$ and 3DDA, \textsc{LangSteer} stays within at most 3.1 percentage points of its unperturbed success rate under four systematic instruction perturbations, while the language-conditioned baseline loses up to 50.4 points and falls as low as 16.3\% on the hardest axis. Additional experiments demonstrate \textsc{LangSteer}'s ability to satisfy scene-grounded spatial and rotational preferences in simulation and on real hardware. Code is available at \href{https://github.com/MIT-CLEAR-Lab/LangSteer}{\textcolor{blue}{\texttt{github.com/MIT-CLEAR-Lab/LangSteer}}}.

\end{abstract}


\begin{figure*}[t]
    \centering
    \includegraphics[width=\textwidth]{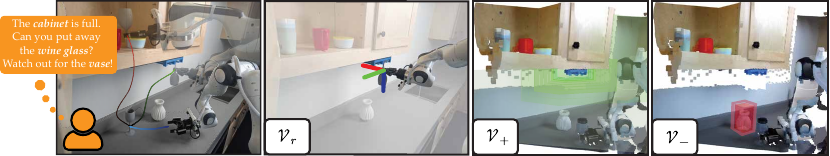}
    \caption{The base policy supports two valid placements for the wine glass (\textbf{left}): upright in the cabinet or inverted on the rack. From the user's instruction, \textsc{LangSteer} derives a target orientation, an affordance region, and an avoidance region (\textbf{right}), and steers the frozen policy toward the desired mode.}
    \label{fig:teaser}
    \vspace{-1.5em}
\end{figure*}
\section{INTRODUCTION}
\label{sec:intro}

Modern robot policies can execute a remarkable range of manipulation tasks~\cite{octo,pi05,openvla}, but deploying these policies in human environments requires adapting to the specific situation or person being helped. Consider Fig.~\ref{fig:teaser}, where the human asks the robot to put away the wine glass, adding that the cabinet is full. The robot may already know how to place a glass in the cabinet or on the wine rack. But with the cabinet full, only one placement is valid, and determining this requires interpreting the scene and the instruction together. The policy has already learned several \textit{modes}---or distinct executions---for this task; the challenge is determining which mode the human intends in the current scene.

Many generative robot policies, including language-conditioned diffusion policies and vision-language-action models (VLAs), tackle this issue by conditioning action generation on a learned embedding of the instruction, fused with the scene observations~\cite{3d-diffuser-actor,diffusion-policy,octo,openvla,pi0,rdt1b}. This coupling works well when the instruction-scene pairing matches the training distribution, but is brittle in the real world~\cite{jia2025learning,guo2026robustnessvisionlanguageactionmodelmultimodal}. People paraphrase, add irrelevant detail, or omit information they find obvious~\cite{clark1986clark,chisari2025ambiguity,peng2024plga}, and any phrasing the policy did not see during training can degrade performance unpredictably. When this happens, the policy has no way to separate a failure to understand the instruction from a failure to execute the skill: both are buried in the same action model. The usual fix is to collect more language-annotated expert demonstrations and retrain or fine-tune the policy~\cite{openvla}, which does not scale to the combinatorial ways of describing the situations an environment presents and the ways people naturally express their preferences.

The underlying issue is that understanding what a person wants and knowing how to move are different problems, but language-conditioned policies try to solve them both with the same model. Our key insight is that semantic task specification and low-level motion generation should be \textit{decoupled}. Grounding an instruction requires reasoning over the current scene, the objects in it, and the constraints the person may leave implicit; generating the motion requires staying within the contact-rich behaviors the policy learned. By separating these two roles, the robot can ground the instruction against the scene's constraints, without having to retrain the policy or compromise its learned skills.

We introduce \textsc{\textbf{LangSteer}}, an inference-time steering framework that separates language understanding from motion generation. Alongside the policy's native language input, \textsc{LangSteer} uses a vision-language model (VLM) to write short programs that construct spatial value maps and orientation targets from the instruction and detected object geometry. These maps encode where the robot should move, what to avoid, and which orientations it should prefer. The robot then steers the pretrained policy by injecting gradients of those value maps into the policy's denoising process through classifier guidance. The pretrained policy supplies contact-rich motion, the value maps supply scene-grounded semantic structure, and the base policy's weights remain unchanged at deployment time. 
Existing steering methods use user-provided signals like goal images~\cite{dynaguide} or hand-specified costs~\cite{itps}, or derive rewards from language using scene keypoints~\cite{vls}. \textsc{LangSteer} instead generates dense spatial value maps from the instruction and scene geometry, providing an automatic interface for expressing preferences.

Our contributions are threefold: (1) an evaluation of how instruction distillation and steering affect robustness to language variation, showing that \textsc{LangSteer} remains within 3.1 percentage points of its unperturbed success rate under four systematic instruction perturbations, while the language-conditioned baseline drops by up to 50.4 percentage points; (2) a language-derived steering interface that combines dense positional value maps with orientation targets to express scene-grounded preferences; and (3) demonstrations of this interface with a real perception pipeline on a Franka manipulator. Additional simulation experiments examine the steering representation by comparing it with keypoint-based guidance. Together, these experiments show that dense 3D value maps enable inference-time steering of fixed robot policies toward scene-grounded intent without retraining.


\section{RELATED WORK}
\label{sec:relatedworks}

\noindent\textbf{Language-Conditioned Generative Policies for Manipulation.} Language-conditioned diffusion policies condition action generation on a scene observation and a sentence embedding, establishing a learned visuomotor backbone for language-conditioned manipulation~\cite{3d-diffuser-actor,diffusion-policy}. VLM-backed VLAs extend this design by sharing a pretrained vision-language model with the action head, producing generalist policies whose scene reasoning and instruction understanding reside in the same parameters~\cite{pi0,pi05,rdt1b,chained-diffuser,octo,openvla,gr00t}. In both cases the instruction interface is entangled with the policy weights: the parameters that generate contact-rich motion also interpret the instruction, so the mapping from instruction to action is fixed at training time and degrades on phrasings absent from the training distribution. \textsc{LangSteer} retains the visuomotor backbone and native language interface of such a policy, supplying scene-grounded guidance from an external module at inference time.

\noindent\textbf{LLM-Generated Spatial Representations.} A separate line of work places language understanding outside the policy, in an explicit and inspectable spatial representation over the scene. An LLM translates the instruction into a structure the controller consumes directly, ranging from 3D voxel value maps to executable scene-API programs to relational keypoint constraints~\cite{voxposer,code-as-policies,rekep,moka}. Because an instruction and its paraphrases yield the same spatial structure, these methods are robust to variation in phrasing. Their limitation lies in the downstream controller: the representation is consumed by sampling-based planning~\cite{voxposer}, optimization~\cite{rekep}, or scripted primitives~\cite{code-as-policies,moka}, none of which recover the contact-rich behavior of a learned visuomotor policy. \textsc{LangSteer} adopts this value-map representation and applies it as a steering signal for a generative policy.

\noindent\textbf{Classifier Guidance.} Inference-time steering injects the language signal into a frozen policy's denoising loop without retraining it, adapting classifier guidance~\cite{classifier-guidance} and its training-free generalizations~\cite{universal-guidance,training-free-guidance} from image generation to robot diffusion policies. Methods that use inference-time steering differ mainly in the steering signal they admit. Some methods~\cite{dynaguide} use goal images which require a fresh visual exemplar for each task, while energy- and cost-based steering~\cite{omniguide,itps} require the user to hand-specify every term. VLS~\cite{vls} is the first to steer with language, using a VLM to derive rewards over semantically grounded keypoints. Because these keypoints anchor the reward to a sparse set of scene locations, the signal cannot express fine-grained preferences over how a trajectory moves through the scene or how it interacts with an object. \textsc{LangSteer} instead derives a continuous 3D value map from the instruction, expressing intent as a dense field over workspace coordinates rather than at a handful of keypoints.


\section{METHOD}
\label{sec:method}

\begin{figure*}[t]
    \centering
    \includegraphics[width=\textwidth]{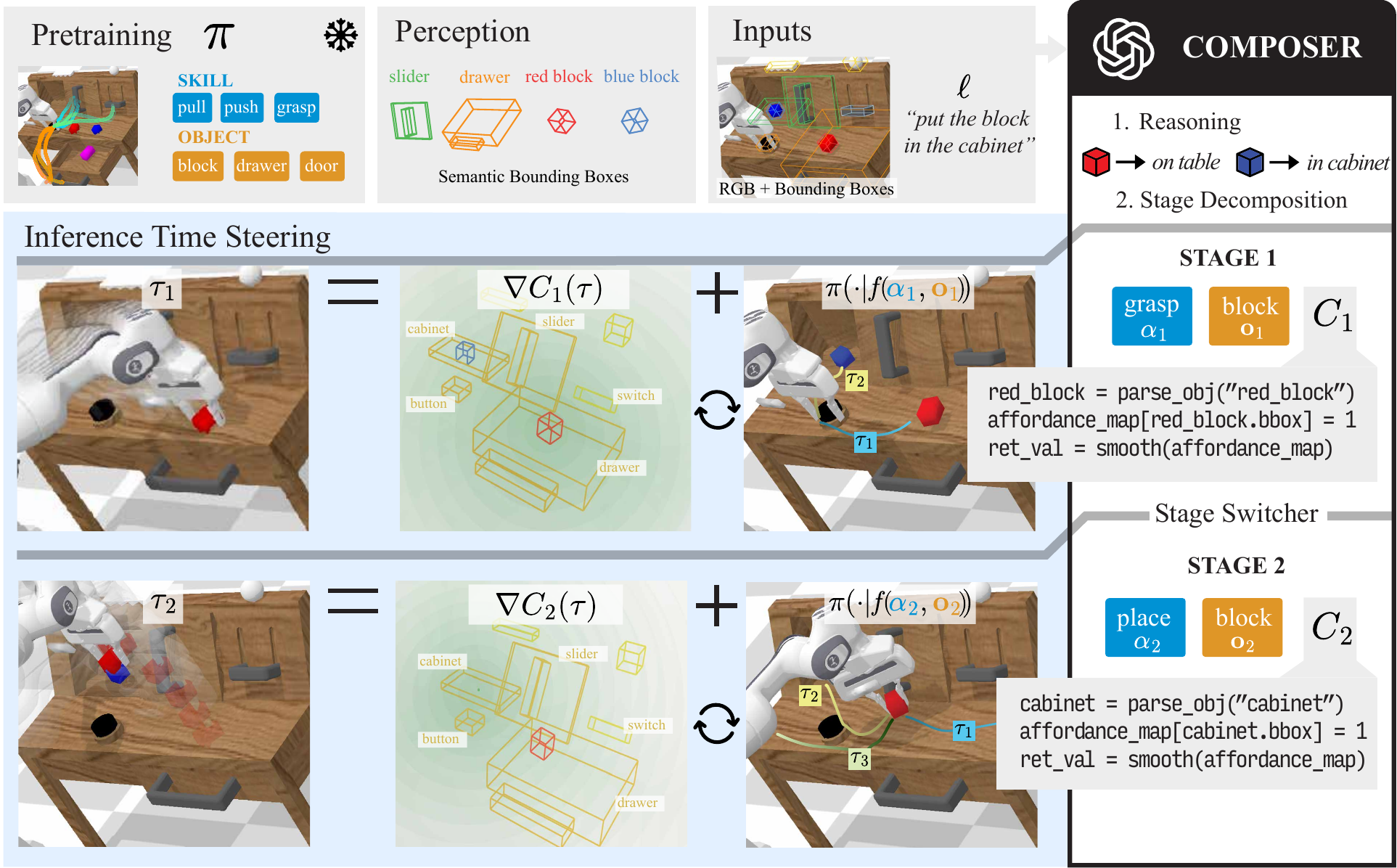}
    \caption{\textbf{\textsc{LangSteer} architecture.} The VLM composer takes the instruction $\ell$ and a scene snapshot with 3D bounding boxes, decomposes the task into stages, and generates short programs that construct stage-specific value maps. At each stage, the map gradient steers the pretrained policy toward the desired behavior; a stage switcher then advances execution to the next subtask.}
    \label{fig:architecture}
    \vspace{-1.5em}    
\end{figure*}

We consider generative robot policies that iteratively transform noise into action trajectories, including diffusion and flow-matching policies.
For a given scene and task instruction, these policies can represent several \emph{modes}---families of trajectories corresponding to distinct executions, such as placing a wine glass upright on a shelf or inverted on a rack. Given a user instruction $\ell$, our goal is to steer the policy towards an execution that satisfies $\ell$ in the current scene, using its learned skills without changing its weights.

\textsc{LangSteer} uses a VLM, which we call the \textit{composer}, to interpret $\ell$ together with the scene and express the inferred preferences geometrically. The composer writes short programs that query object bounding boxes and construct an affordance map $\mathcal{V}_+$, an avoidance map $\mathcal{V}_-$, and a target orientation $\mathcal{V}_r \in \mathrm{SO}(3)$. 
These define a trajectory cost whose gradient guides the policy's iterative sampling process. For exposition, we focus here on denoising diffusion probabilistic models (DDPM)~\cite{ddpm}, where guidance enters the denoising loop as a correction to the predicted noise. We also apply the value map to flow-matching policies in our experiments, where guidance instead corrects the predicted velocity.

\subsection{Steering with Value Maps}
\label{sec:conditioning}

\noindent\textbf{Preliminaries.} The robot observes its environment at each control step $t$ through posed RGB-D cameras that yield a 3D point cloud $P_t \in \mathbb{R}^{N \times 3}$ and the robot's pose $q_t$, collected as $o_t = (P_t, q_t)$. The robot's goal is to complete a task for a person in the environment, specified as a natural-language instruction $\ell$ at the start of the task. The robot acts via a pretrained diffusion policy $\pi_\phi(\tau_{t:t+H} \mid o_t, c)$, where $c$ denotes its native language conditioning~\cite{3d-diffuser-actor}. The policy generates an end-effector trajectory $\tau_{t:t+H} = (a_t, \dots, a_{t+H})$, with each action $a_k \in \mathbb{R}^D$ encoding a 6-DoF pose and a gripper command. The diffusion policy consists of a network $\epsilon_\phi(\tau^i,i\mid o_t,c)$ that is trained to estimate the Gaussian noise added to a demonstration. At inference time, we follow the DDPM formulation~\cite{ddpm} to sample a clean trajectory: starting from Gaussian noise $\tau^T \sim \mathcal{N}(\mathbf{0}, \mathbf{I})$ of matching shape, the learned noise predictor $\epsilon_\phi(\tau^i, i \mid o_t, c)$ refines $\tau^i$ across diffusion steps $i = T, T{-}1, \dots, 1$ into a clean trajectory $\tau^0$.

\noindent\textbf{Decoupling Language from the Policy.} Language-conditioned policies set $c$ to an encoding of $\ell$, training a single learned mapping from the instruction and the scene to a trajectory. This couples two demands on the same parameters: resolving what an open-ended instruction means against the scene, and generating the motion that satisfies it. In \textsc{LangSteer}, we separate these roles by processing the original $\ell$ externally into value maps that ground the instruction in the scene.
Conditioning the policy on the full instruction can still bias it toward an execution that competes with the scene-grounded steering signal. To reduce this interference, we examine the use of \emph{instruction distillation}: the VLM composer rewrites $\ell$ into a short instruction $\ell_{\mathrm{distill}}$ that retains the requested skill and the object class. The rewrite can omit instance-specific attributes and spatial qualifiers: for example, \textit{``pick up the red block on the left of the table''} becomes \textit{``pick up the block.''} The resulting instruction can be inherently ambiguous when several instances of that object class are present. 
When distillation is used, $c$ encodes $\ell_{\mathrm{distill}}$; otherwise, it encodes $\ell$. 
In both cases,
the composer uses the original instruction and scene to specify the intended instance and execution through the value maps. Instruction distillation is performed at inference time and is optional. Since removing details can also discard useful conditioning, we evaluate distillation and steering independently, including steering with the original instruction.

\noindent\textbf{The VLM Composer.}
Identifying the desired mode often requires reasoning about context beyond the instruction.
In the example in Fig.~\ref{fig:architecture} with a red block on the table and a blue block in the cabinet, given \textit{``Put the block in the cabinet''}, the user is likely referring to the red block, even though their instruction isn't explicit about it.
VLMs trained on internet-scale data carry common-sense priors over objects, scenes, and the everyday inferences people make, so we use our VLM composer to resolve the task specification in a similar way.
The composer reads $\ell$, an RGB snapshot of the scene, and a set of 3D bounding boxes for objects in the workspace, each labeled with its semantic class. The snapshot grounds the composer's language in the scene, and the bounding boxes give $\ell$'s referents concrete geometry to attach to.

From these inputs, the VLM writes short programs that generate the value maps, referencing the bounding boxes by name and using whichever one is relevant.
We run the programs against the current scene to produce $(\mathcal{V}_+, \mathcal{V}_-, \mathcal{V}_r)$, and re-run them whenever the scene changes so the maps stay current with the workspace. Because the maps are built by code, they are inspectable and dynamic. And because perception is separate from the policy, the composer can also ground value maps on any object the perception pipeline detects, including ones the policy was never trained on.

\noindent\textbf{Constructing Value Maps.} Each value map encodes one kind of constraint over the scene, and a single map can fuse contributions from any number of objects that impose that kind of constraint. The affordance map $\mathcal{V}_+ : \mathcal{W} \to [0,1]$ over a discretized workspace $\mathcal{W} \subset \mathbb{R}^3$ marks regions the end-effector should move toward, with higher values denoting stronger attraction. The avoidance map $\mathcal{V}_- : \mathcal{W} \to [0,1]$ marks regions it should keep clear of, with higher values denoting stronger repulsion. The rotation target $\mathcal{V}_r \in \mathrm{SO}(3)$ guides the end-effector's orientation to a target whenever needed, and is absent otherwise. We combine the positional maps into a scalar cost field $C_{pos} : \mathcal{W} \to \mathbb{R}$ over the workspace, evaluated at a point $\mathbf{x} \in \mathcal{W}$ as
\begin{equation}
    C_{pos}(\mathbf{x}) = 1 - \bar{\mathcal{V}}_+(\mathbf{x}) + \lambda_a \, \bar{\mathcal{V}}_-(\mathbf{x}),
    \label{eq:cost}
\end{equation}
where $\bar{\mathcal{V}}_+, \bar{\mathcal{V}}_-$ are the min-max normalized affordance and avoidance maps, and $\lambda_a$ trades them off. For orientation, $\mathcal{V}_r$ pulls each waypoint toward a per-waypoint target on the geodesic between its current forecast $\hat{R}_k$ and $\mathcal{V}_r$. We construct this target with spherical linear interpolation (SLERP), $R^{\star}_k = \mathrm{SLERP}(\hat{R}_k, \mathcal{V}_r, \alpha_k)$, with $\alpha_k$ ramping along the horizon so early waypoints turn only slightly and later ones approach $\mathcal{V}_r$. We measure deviation from this target in the 6D rotation representation $\rho$ the policy operates in,
\begin{equation}
    C_{\mathrm{rot},k}(R) = \tfrac{1}{2}\,\bigl\lVert \rho(R) - \rho(R^{\star}_k) \bigr\rVert^2 ,
    \label{eq:rotcost}
\end{equation}
which yields the rotation gradient as the residual $\rho(\hat{R}_k) - \rho(R^{\star}_k)$. Targeting a nearby point on the geodesic rather than $\mathcal{V}_r$ itself keeps each step's rotation correction within the policy's training distribution.

\noindent\textbf{Forecasting the Clean Trajectory.} 
At diffusion step $i$, the intermediate trajectory $\tau^i$ still contains noise, so the value map won't give a reliable cost estimate.
Therefore, at each step, we forecast the clean trajectory the policy is converging toward, $\hat\tau^0$, and evaluate the value map costs on that estimate. Tweedie's formula~\cite{tweedie} gives this forecast in closed form as the posterior mean of $\tau^0$ conditioned on the current $\tau^i$, $\hat{\tau}^0 = (\tau^i - \sqrt{1 - \bar{\alpha}_i}\;\epsilon_\phi(\tau^i, i \mid o_t, c)) / \sqrt{\bar{\alpha}_i}$, where $\bar{\alpha}_i$ is the cumulative noise schedule. We invert the base policy's input normalization to map these waypoints back to world coordinates, then read the value-map costs at each one.

\noindent\textbf{Value-Map Gradient Steering.} We define a trajectory-level cost and inject its gradient into the denoising loop. We use $k$ to denote denoising progress, with $k=1$ corresponding to the initial noise distribution and $k=0$ to the clean action trajectory; for diffusion models, $k$ corresponds to the discrete denoising index (normalized to $[0,1]$), while for flow matching it is continuous. Given the forecasted trajectory $\hat\tau^0$, the total cost is
\begin{equation}
    C_{\mathrm{total}}(\hat\tau^0) = \sum_{k=t}^{t+H} \left[\, C_{pos}(\hat{p}_k) + \lambda_r\, C_{\mathrm{rot},k}(\hat{R}_k) \,\right],
    \label{eq:total_cost}
\end{equation}
where $\hat{p}_k$ and $\hat{R}_k$ are the world-frame position and rotation of the $k$-th forecasted waypoint, and $\lambda_r$ weighs orientation against position. We apply a classifier-guidance correction to the noise predictor,
\begin{equation}
\begin{split}
\hat\epsilon =  \epsilon_\phi(\tau^i, i \mid o_t, c)  + \eta\, s(i)\, \frac{\sqrt{\bar{\alpha}_i}}{\sqrt{1 - \bar{\alpha}_i}}\, \nabla_{\hat\tau^0} C_{\mathrm{total}}(\hat\tau^0)
\end{split}
    \label{eq:guided_noise}
\end{equation}
with guidance strength $\eta > 0$ and the Tweedie Jacobian factor converting the $\hat\tau^0$-space gradient into $\epsilon$-space. Because 3D Diffuser Actor denoises position and rotation through separate noise heads, we route the rotational component of $\nabla_{\hat\tau^0} C_{\mathrm{total}}$ through the rotation head with the Jacobian factor of its own schedule, and pass $\hat\epsilon$ to the standard DDPM update in place of $\epsilon_\phi$. Early in denoising, the forecast $\hat\tau^0$ can be inaccurate, so we optionally disable guidance for diffusion steps above a threshold.
Within the guided window, a linear schedule $s(i) \in [s_{\min}, 1]$ decays the strength to $s_{\min}$ at $i = 0$.
This reduces the steering correction during the final denoising steps, allowing the base policy to refine the trajectory with less external guidance.
\begin{figure*}
    \centering
    \includegraphics[width=0.95\textwidth]{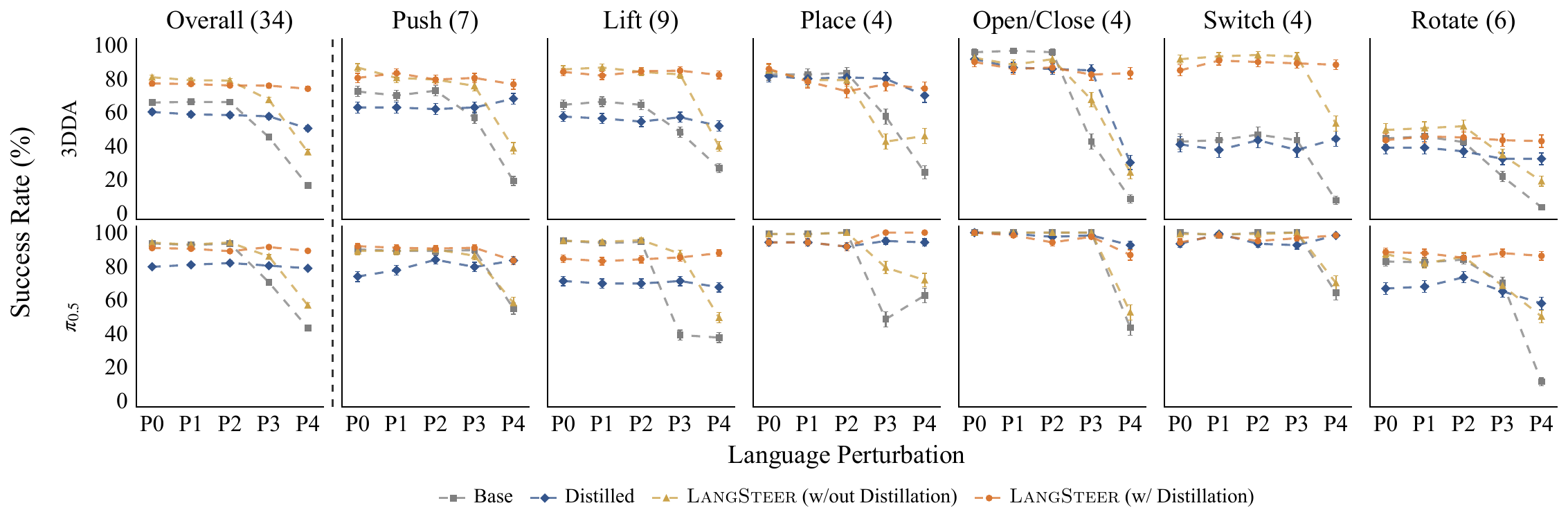}
    \vspace{-1em}
    \caption{\textbf{Success rate} across language perturbations P0--P4 for 34 CALVIN tasks, grouped by task type. The top row shows 3D Diffuser Actor (3DDA) augmented with \textsc{LangSteer}, while the bottom row shows $\pi_{0.5}$ augmented with \textsc{LangSteer}. Columns report results overall and for each task group.}
    \vspace{-1.5em}
    \label{fig:calvin_combined}
\end{figure*}

\subsection{Implementation Details}
\label{sec:impl}

\noindent\textbf{Policy Architecture.} We implement \textsc{LangSteer} on 3D Diffuser Actor~\cite{3d-diffuser-actor}, a conditional DDPM with separate position and rotation noise schedules that conditions on a CLIP~\cite{clip} text embedding of the instruction, as well as a VLA architecture, $\pi_{0.5}$~\cite{pi05}. For CALVIN, we train the 3DDA architecture and fine-tune $\pi_{0.5}$ on a mixture of specific descriptions and ambiguous instructions that omit identifying details for tasks with multiple valid executions. The checkpoints retain their native language pathways and are shared by all four evaluation conditions. Instruction distillation and value-map steering act only at inference time, with no further changes to policy parameters.

\noindent\textbf{Value Map Construction.} The composer is OpenAI's GPT-5.4-mini~\cite{gpt54mini}, a vision-language model that we prompt with the instruction, an overhead RGB snapshot of the scene, and a set of labeled 3D bounding boxes. We expose the perception module to the composer as a small Python API, paired with helper routines that write values into an empty workspace voxel grid. For each value map, the composer returns a program that queries the named objects it needs and uses these routines to populate sparse voxel assignments, which we smooth into the continuous fields $\mathcal{V}_+$ and $\mathcal{V}_-$.

\noindent\textbf{Steering.} We precompute $\nabla C_{pos}$ on the voxel grid at the start of each stage, so the position term at each waypoint reduces to a single trilinear lookup. The rotation term is the closed-form residual to the per-waypoint SLERP target. Position and rotation carry independent Jacobian factors that follow their respective noise schedules, scaled-linear for position and squared-cosine for rotation. Guidance acts on whichever channels the composer marks active for the stage, and the gripper channel uses the unmodified noise prediction.

\noindent\textbf{Multi-stage Tasks.} The composer can decompose multi-step instructions into a sequence of stages, each with its own value-map programs. \textit{``Put the block in the slider''} becomes a grasp stage followed by a place stage. A stage transition fires once the end-effector reaches the basin of the value map from the previous stage, after which we re-run the composer against the updated scene to emit the next $(\mathcal{V}_+, \mathcal{V}_-, \mathcal{V}_r)$.


\section{EXPERIMENTAL RESULTS}
\label{sec:result}

We investigate three questions about guiding learned manipulation skills with language, motivating the \textsc{LangSteer} model.
\textbf{Q1}: How should language information be divided between policy conditioning and external steering?
\textbf{Q2}: How should the language guidance be represented for effective steering towards scene-grounded preferences?
\textbf{Q3}: Does \textsc{LangSteer} work with real perception and control?
We study \textbf{Q1} on the CALVIN benchmark~\cite{calvin}, using systematic changes in wording and underspecification. \textbf{Q2} compares steering representations across six custom Isaac Sim~\cite{NVIDIA_Isaac_Sim} scenarios. We evaluate \textbf{Q3} on a real Franka manipulator.
\vspace{-0.5em}
\subsection{Dividing Language between Conditioning and Steering}
\label{sec:calvin}

\noindent\textbf{Evaluation Setup.}
To answer \textbf{Q1}, we evaluate how instruction distillation and language-based steering contribute to task execution on the CALVIN benchmark~\cite{calvin}. CALVIN is a tabletop manipulation environment with 34 tasks spanning block manipulation, articulated objects, and state changes. The benchmark itself does not stress the language interface beyond the original annotations, so we construct a perturbation experiment over the same task set. We evaluate each task individually, with 30 trials per task, condition, and perturbation, and report success pooled over trials.

We compare the original instructions (\textbf{P0}) with four types of perturbation:
[\textbf{P1}]~\textbf{Synonym substitution} replaces action verbs or object descriptors with synonyms while preserving sentence structure;
[\textbf{P2}]~\textbf{Syntactic restructuring} reorders the sentence while preserving its semantics (e.g., ``push the red block left'' $\to$ ``move the red block toward the left side of the table'');
[\textbf{P3}]~\textbf{Verbose overspecification} adds irrelevant detail;
[\textbf{P4}]~\textbf{Scene-grounded underspecification} removes disambiguating detail that must be recovered from the workspace (e.g., ``move the block left'' when several blocks are present).
P1--P3 preserve the instruction's meaning while changing how it is expressed. For P4, we use starting scenes in which the omitted details can be resolved from scene context, making the intended execution unambiguous.

We vary distillation and steering independently using the same frozen checkpoint, which lets us measure the effect of simplifying the policy's language input and the benefit of adding value-map guidance. 

\textbf{Base} is the frozen policy with native language conditioning and no steering. \textbf{Distilled} receives the short skill instruction described in Sec.~\ref{sec:conditioning} through the same language pathway, without steering. \textbf{Base + steering} retains the original policy input and adds value-map guidance, isolating the contribution of the steering gradient. \textbf{Distilled + steering}, the full \textbf{\textsc{LangSteer}} configuration, combines the distilled policy input with value-map steering. In both steered conditions, the composer receives the original instruction and scene context.
We test \textsc{3D Diffuser Actor}, a language-conditioned policy~\cite{3d-diffuser-actor}, and \textsc{$\pi_{0.5}$}, a VLM-backbone policy~\cite{pi05}.

\newcommand{\isaacresult}[2]{%
  \makebox[.132\textwidth][c]{%
    \makebox[.104\textwidth]{#1\hfill #2}%
  }%
}
\newcommand{\isaacstoveresult}[2]{%
  \makebox[.132\textwidth][c]{%
    \makebox[.119\textwidth]{#1\hfill #2}%
  }%
}
\newcommand{\isaacoverall}[2]{%
  \begingroup\setlength{\fboxsep}{0pt}%
  \hspace{-\tabcolsep}\colorbox{black!7}{%
    \makebox[\dimexpr.132\textwidth+2\tabcolsep\relax][c]{%
      \rule[-.35ex]{0pt}{2.45ex}\makebox[.104\textwidth]{#1\hfill #2}%
    }%
  }\hspace{-\tabcolsep}\endgroup
}
\newcommand{\isaacstoveoverall}[2]{%
  \begingroup\setlength{\fboxsep}{0pt}%
  \hspace{-\tabcolsep}\colorbox{black!7}{%
    \makebox[\dimexpr.132\textwidth+2\tabcolsep\relax][c]{%
      \rule[-.35ex]{0pt}{2.45ex}\makebox[.119\textwidth]{#1\hfill #2}%
    }%
  }\hspace{-\tabcolsep}\endgroup
}
\begin{table*}[!t]
\centering
\setlength{\abovecaptionskip}{2pt}
\setlength{\belowcaptionskip}{2pt}
\footnotesize
\caption{Task completion with preference satisfaction in Isaac Sim environments.}
\vspace{-0.5em}
\label{tab:isaac_row}
\scriptsize
\setlength{\tabcolsep}{2.2pt}
\renewcommand{\arraystretch}{1.00}
\begin{tabular}{@{}lllllll@{}}
\toprule
\multicolumn{1}{c}{} & \multicolumn{2}{c}{\textit{Explicit intent}}
& \multicolumn{4}{c}{\textit{Implicit intent}} \\
\cmidrule(lr){2-3}\cmidrule(l){4-7}
& \includegraphics[width=.132\textwidth,trim={54 0 54 0},clip]{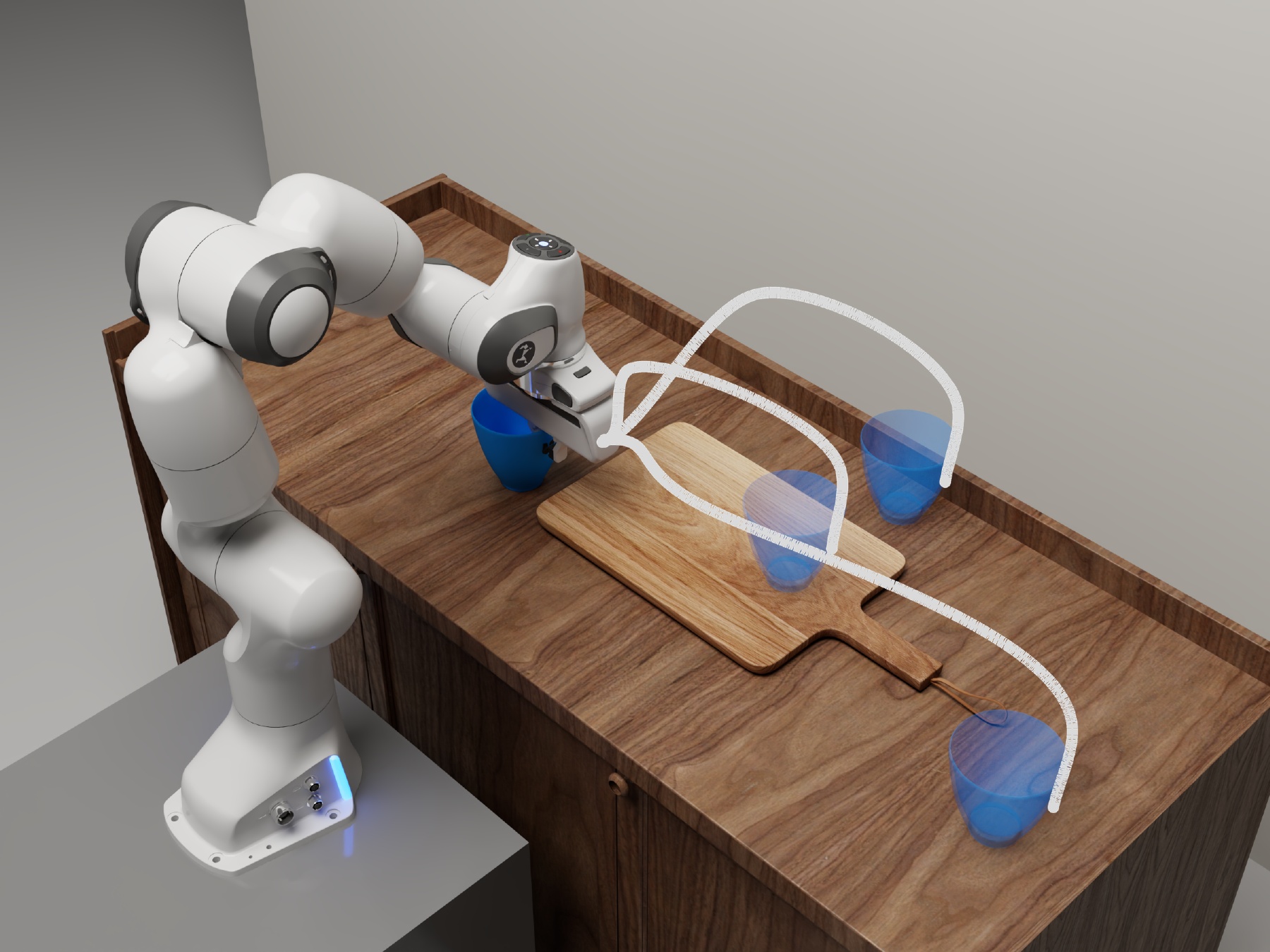}
& \includegraphics[width=.132\textwidth,trim={65 0 97 0},clip]{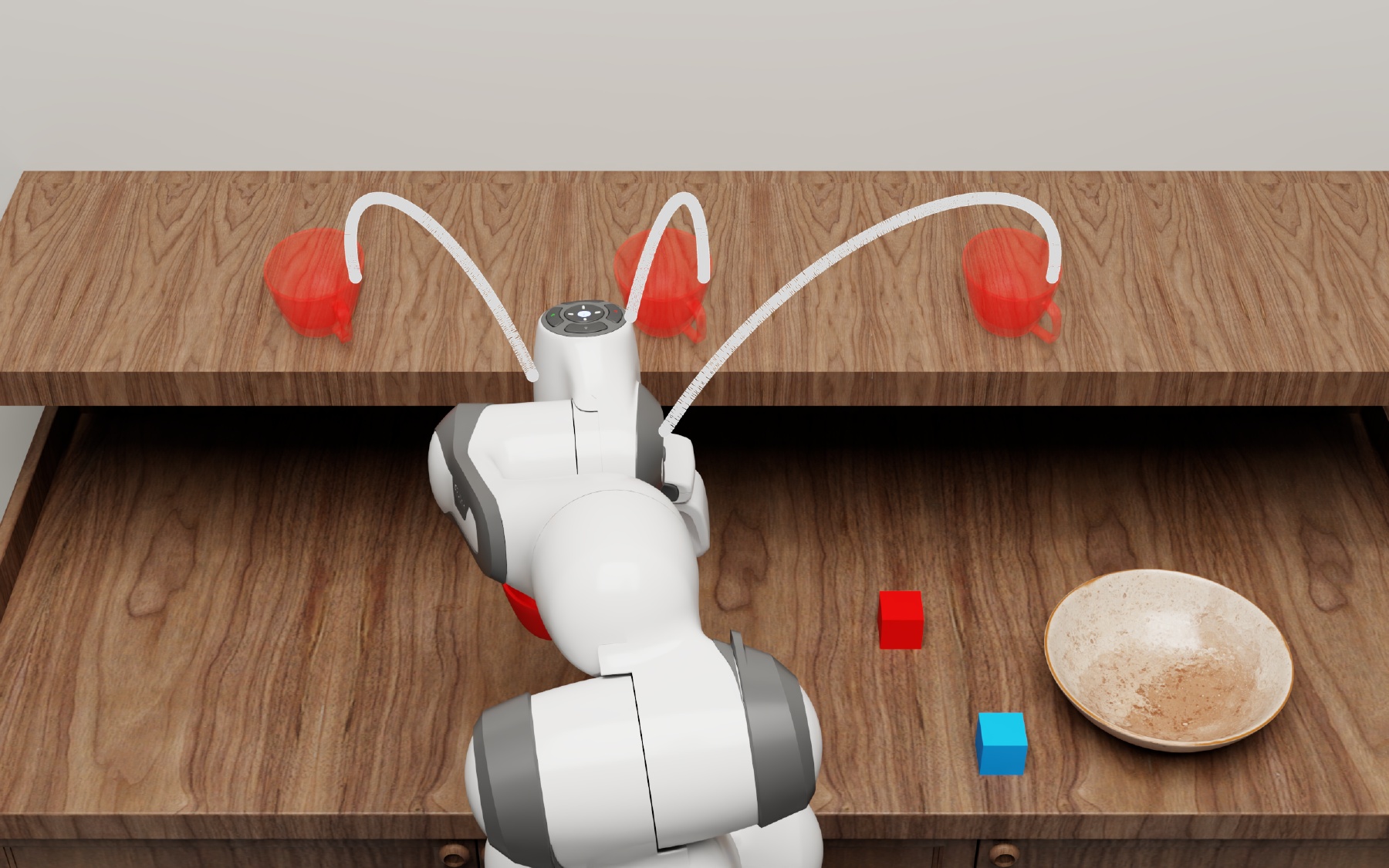}
& \begingroup\setlength{\fboxsep}{0pt}%
  \colorbox[rgb]{0.73,0.72,0.70}{\begin{minipage}[b][.132\textwidth][c]{.132\textwidth}
  \centering
  \includegraphics[width=\linewidth,trim={97.2 0 60 0},clip]{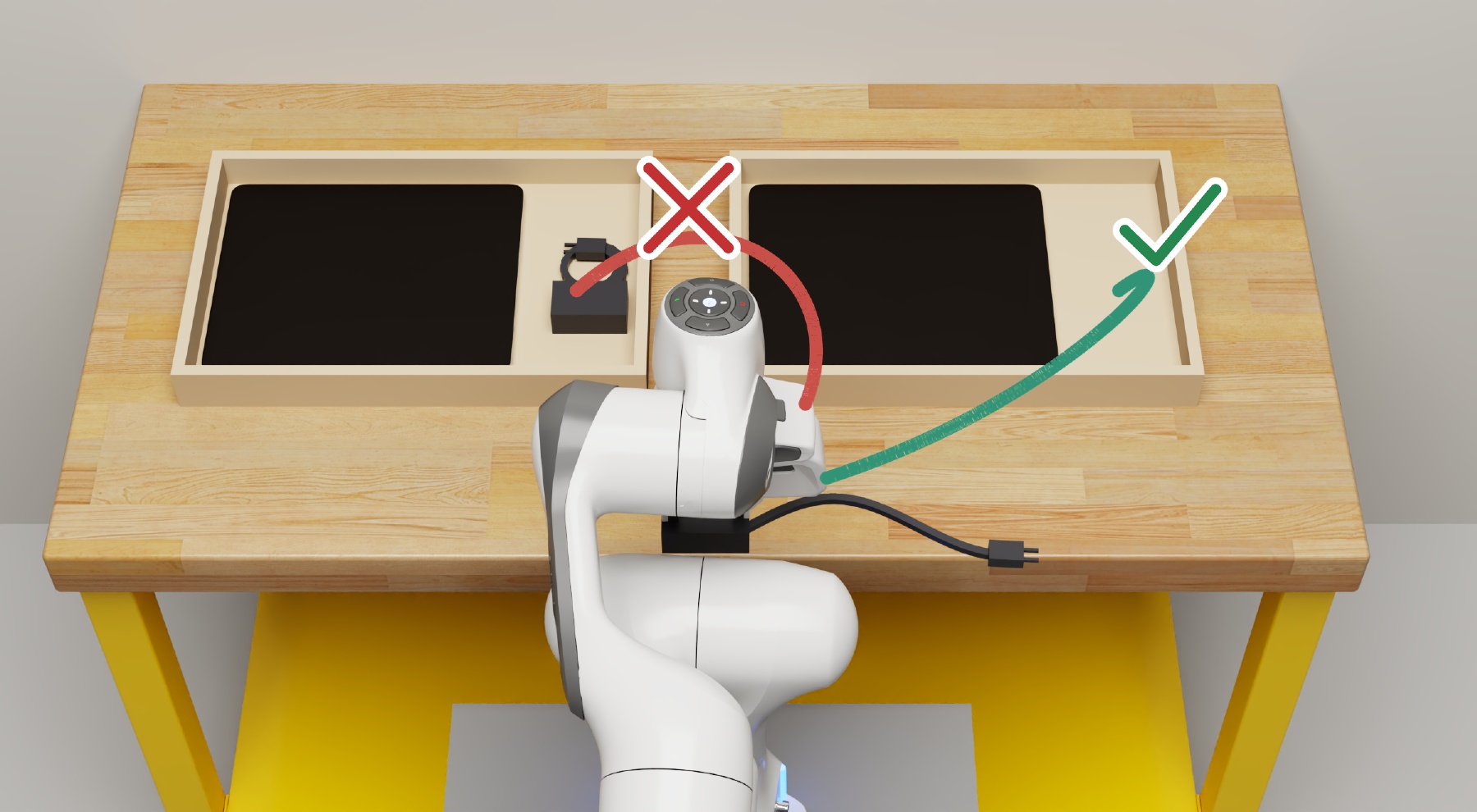}
  \end{minipage}}\endgroup
& \includegraphics[width=.132\textwidth,trim={54 0 54 0},clip]{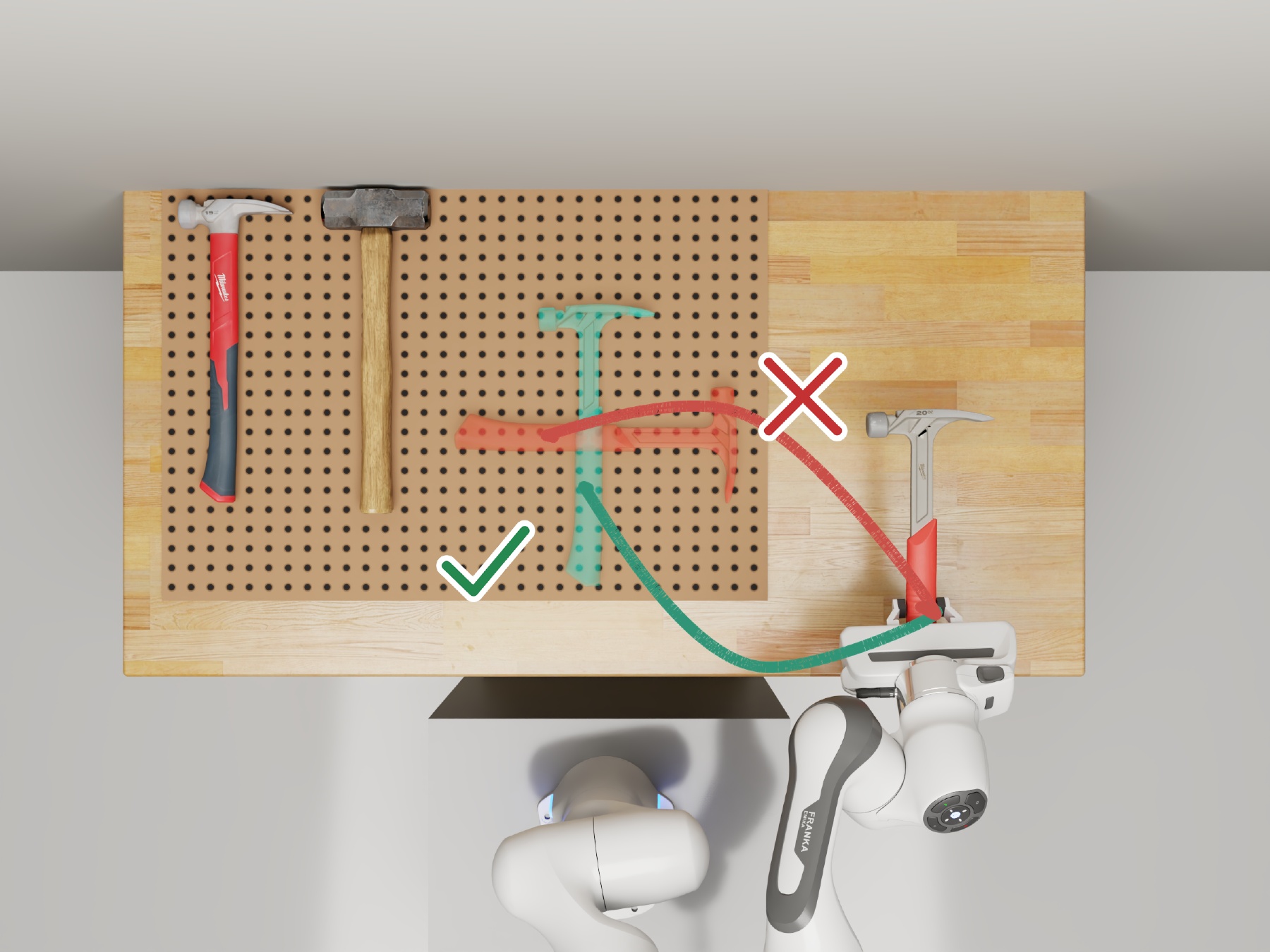}
& \begingroup\setlength{\fboxsep}{0pt}%
  \colorbox[rgb]{0.73,0.72,0.70}{\begin{minipage}[b][.132\textwidth][c]{.132\textwidth}
  \centering
  \includegraphics[width=\linewidth,trim={80 0 67 0},clip]{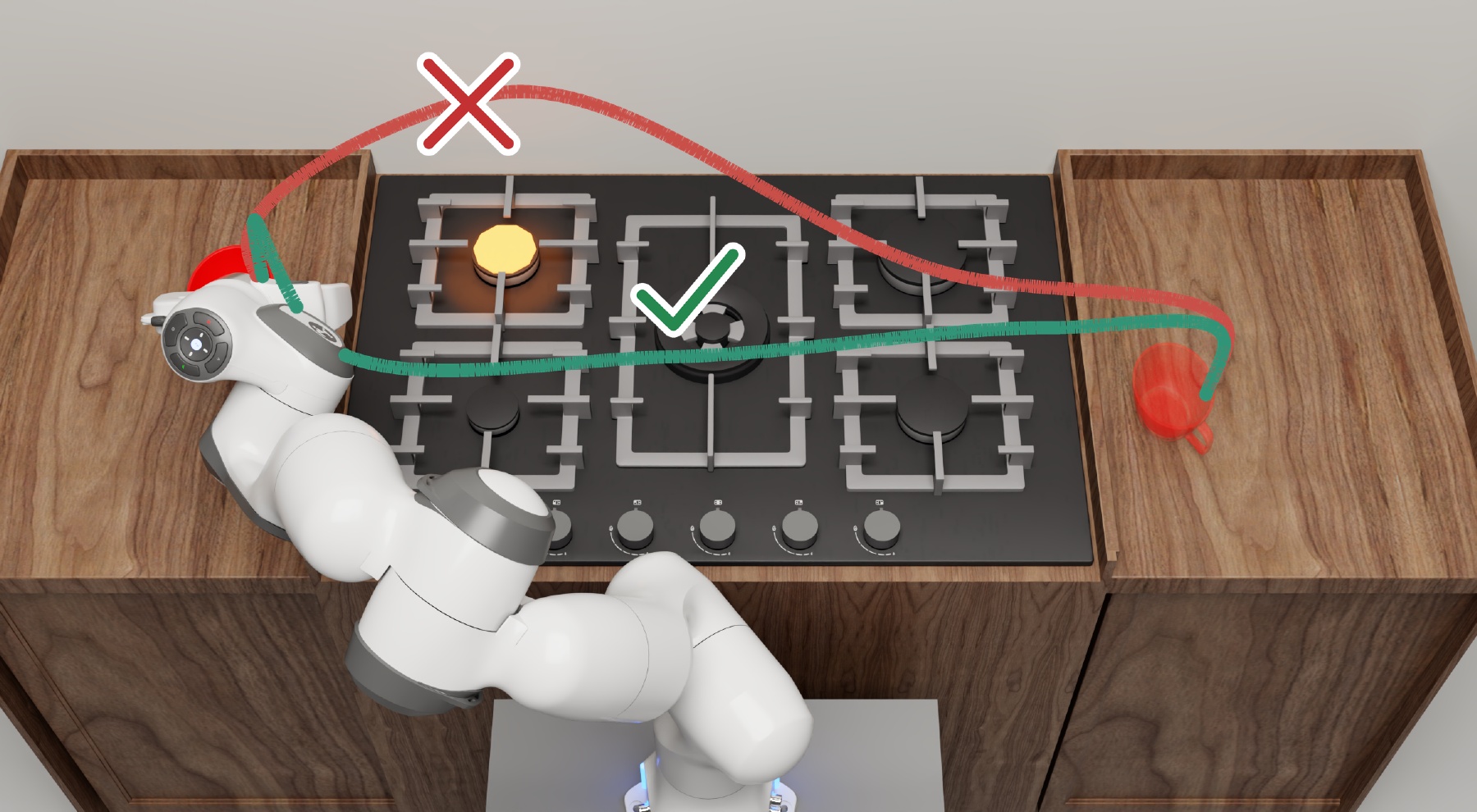}
  \end{minipage}}\endgroup
& \includegraphics[width=.132\textwidth,trim={54 0 54 0},clip]{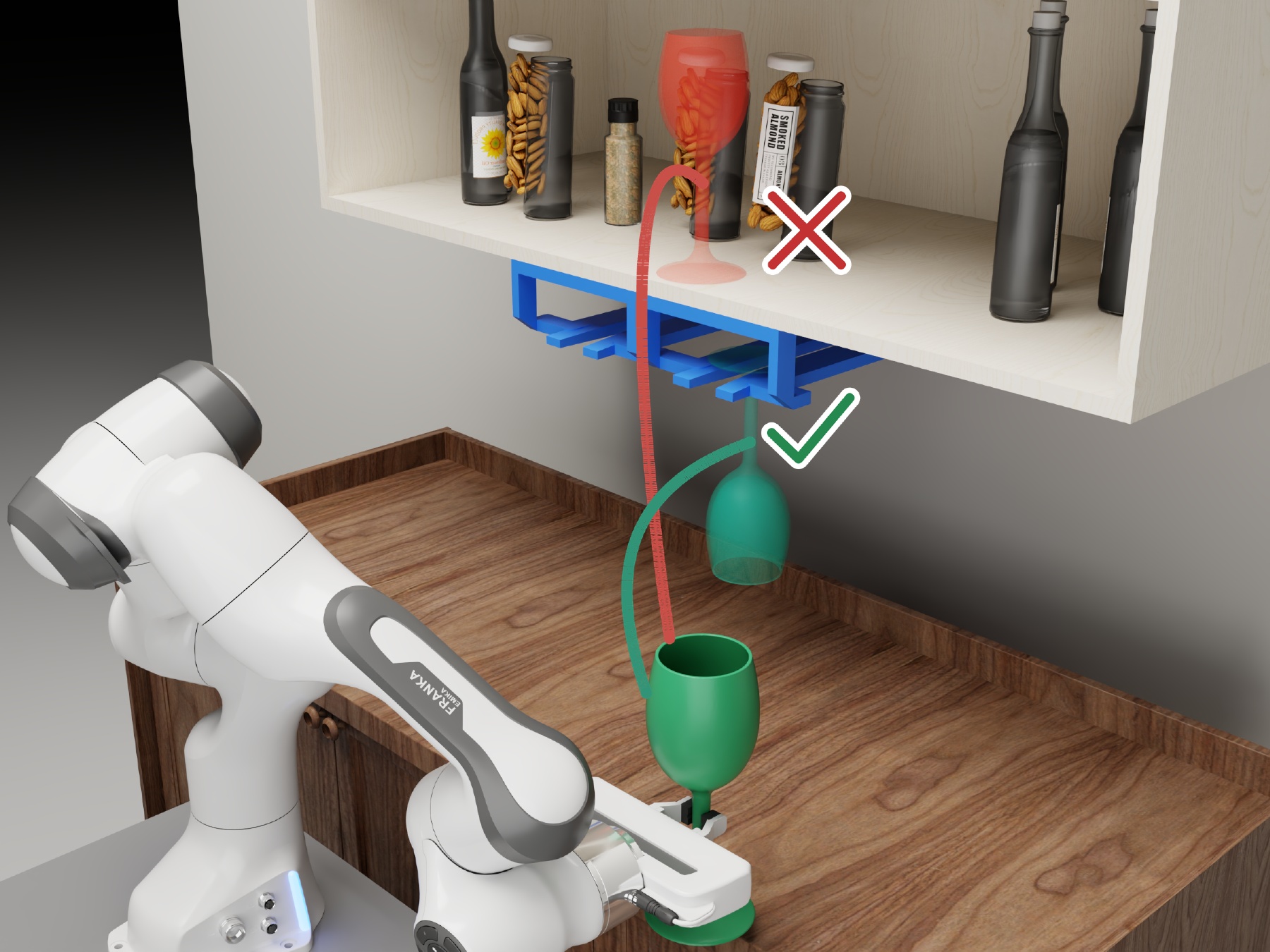} \\

& \multicolumn{1}{c}{\shortstack{\textbf{Bowl}\\placement\\ \texttt{goal}}}
& \multicolumn{1}{c}{\shortstack{\textbf{Mug}\\placement\\ \texttt{goal}}}
& \multicolumn{1}{c}{\shortstack{\textbf{Laptop}\\kitting\\ \texttt{goal}}}
& \multicolumn{1}{c}{\shortstack{\textbf{Toolboard}\\alignment\\ \texttt{rotation}}}
& \multicolumn{1}{c}{\shortstack{\textbf{Stovetop}\\avoidance\\ \texttt{path constraint}}}
& \multicolumn{1}{c}{\shortstack{\textbf{Wine}\\racking\\ \texttt{rotation + goal}}} \\
\midrule
\multirow{5}{*}{\textbf{LangSteer}}
& \isaacoverall{\textbf{Overall}}{\textbf{37/40}}
& \isaacoverall{}{\textbf{28/30}}
& \isaacoverall{}{\textbf{19/20}}
& \isaacoverall{}{\textbf{18/20}}
& \isaacstoveoverall{}{\textbf{39/40}}
& \isaacoverall{}{\textbf{14/20}} \\
& \isaacresult{Left}{\textbf{9/10}}
& \isaacresult{Left}{\textbf{9/10}}
& \isaacresult{Left}{\textbf{10/10}}
& \isaacresult{Vertical}{\textbf{8/10}}
& \isaacstoveresult{Top left}{\textbf{9/10}}
& \isaacresult{Shelf}{\textbf{8/10}} \\
& \isaacresult{Right}{\textbf{8/10}}
& \isaacresult{Center}{\textbf{9/10}}
& \isaacresult{Right}{\textbf{9/10}}
& \isaacresult{Rotated}{\textbf{10/10}}
& \isaacstoveresult{Top right}{\textbf{10/10}}
& \isaacresult{Rack}{\textbf{6/10}} \\
& \isaacresult{Top}{\textbf{10/10}}
& \isaacresult{Right}{\textbf{10/10}} & &
& \isaacstoveresult{Bottom left}{\textbf{10/10}} & \\
& \isaacresult{Behind}{\textbf{10/10}} & & &
& \isaacstoveresult{Bottom right}{\textbf{10/10}} & \\
\midrule
\multirow{5}{*}{\textbf{VLS}}
& \isaacoverall{\textbf{Overall}}{14/40}
& \isaacoverall{}{21/30}
& \isaacoverall{}{17/20}
& \isaacoverall{}{8/20}
& \isaacstoveoverall{}{16/40}
& \isaacoverall{}{3/20} \\
& \isaacresult{Left}{0/10}
& \isaacresult{Left}{5/10}
& \isaacresult{Left}{8/10}
& \isaacresult{Vertical}{\textbf{8/10}}
& \isaacstoveresult{Top left}{8/10}
& \isaacresult{Shelf}{3/10} \\
& \isaacresult{Right}{0/10}
& \isaacresult{Center}{8/10}
& \isaacresult{Right}{\textbf{9/10}}
& \isaacresult{Rotated}{0/10}
& \isaacstoveresult{Top right}{6/10}
& \isaacresult{Rack}{0/10} \\
& \isaacresult{Top}{\textbf{10/10}}
& \isaacresult{Right}{8/10} & &
& \isaacstoveresult{Bottom left}{2/10} & \\
& \isaacresult{Behind}{4/10} & & &
& \isaacstoveresult{Bottom right}{0/10} & \\
\midrule
\multirow{5}{*}{\textbf{Base}}
& \isaacoverall{\textbf{Overall}}{12/40}
& \isaacoverall{}{5/30}
& \isaacoverall{}{7/20}
& \isaacoverall{}{7/20}
& \isaacstoveoverall{}{23/40}
& \isaacoverall{}{5/20} \\
& \isaacresult{Left}{3/10}
& \isaacresult{Left}{0/10}
& \isaacresult{Left}{7/10}
& \isaacresult{Vertical}{7/10}
& \isaacstoveresult{Top left}{10/10}
& \isaacresult{Shelf}{5/10} \\
& \isaacresult{Right}{2/10}
& \isaacresult{Center}{5/10}
& \isaacresult{Right}{0/10}
& \isaacresult{Rotated}{0/10}
& \isaacstoveresult{Top right}{8/10}
& \isaacresult{Rack}{0/10} \\
& \isaacresult{Top}{4/10}
& \isaacresult{Right}{0/10} & &
& \isaacstoveresult{Bottom left}{4/10} & \\
& \isaacresult{Behind}{3/10} & & &
& \isaacstoveresult{Bottom right}{1/10} & \\
\midrule
\multirow{5}{*}{$\boldsymbol{\pi}_{0.5}$}
& \isaacoverall{\textbf{Overall}}{1/40}
& \isaacoverall{}{8/30}
& \isaacoverall{}{4/20}
& \isaacoverall{}{3/20}
& \isaacstoveoverall{}{18/40}
& \isaacoverall{}{1/20} \\
& \isaacresult{Left}{0/10}
& \isaacresult{Left}{0/10}
& \isaacresult{Left}{4/10}
& \isaacresult{Vertical}{3/10}
& \isaacstoveresult{Top left}{8/10}
& \isaacresult{Shelf}{1/10} \\
& \isaacresult{Right}{0/10}
& \isaacresult{Center}{8/10}
& \isaacresult{Right}{0/10}
& \isaacresult{Rotated}{0/10}
& \isaacstoveresult{Top right}{8/10}
& \isaacresult{Rack}{0/10} \\
& \isaacresult{Top}{1/10}
& \isaacresult{Right}{0/10} & &
& \isaacstoveresult{Bottom left}{2/10} & \\
& \isaacresult{Behind}{0/10} & & &
& \isaacstoveresult{Bottom right}{0/10} & \\
\bottomrule
\end{tabular}
\vspace{-2em}
\end{table*}

\noindent\textbf{Results.}
Fig.~\ref{fig:calvin_combined} shows that the benefits of distillation and steering depend on the instruction.
\textsc{LangSteer} on 3DDA holds within 3.1 percentage points of its unperturbed success rate across all four perturbations. On \textbf{P0}, steering improves success from 65.8\% for \textbf{Base} to 80.9\% for \textbf{Base + steering}, while \textbf{Distilled} and \textbf{\textsc{LangSteer}} achieve 60.2\% and 77.2\%, respectively. \textbf{Base + steering} also has the highest aggregate success under mild paraphrase (\textbf{P1}) and restructuring (\textbf{P2}). The full framework has the highest aggregate success once the instruction drifts further from the original annotations (\textbf{P3}, \textbf{P4}). These results show that distillation is trading some performance on clear instructions for robustness under larger language changes. With steering enabled, distillation lowers success by up to 3.7 percentage points across \textbf{P0}, \textbf{P1}, and \textbf{P2}, but raises it by 8.4 points on \textbf{P3} and 37.7 points on \textbf{P4}. This is consistent with distillation discarding some useful details on \textbf{P0}--\textbf{P2} while reducing the influence of verbose or underspecified wording on \textbf{P3}--\textbf{P4}. The same effect is seen with the \textsc{$\pi_{0.5}$} backbone.

The benefit of distillation becomes apparent under verbose overspecification (\textbf{P3}) with the 3DDA backbone. \textbf{Base} success falls from 65.8\% on \textbf{P0} to 45.1\% on \textbf{P3}, with the steepest drops on \emph{Open/Close} and \emph{Place}. The instruction's meaning has not changed, but the policy is sensitive to its phrasing. \textbf{Distilled} achieves 57.5\% and \textbf{Base + steering} achieves 67.5\%, indicating that either intervention reduces sensitivity to added detail. Combining them, however, yields 75.9\% for \textsc{LangSteer}. A smaller but similar effect is observed with \textsc{$\pi_{0.5}$} as \textbf{Distilled + steering} yields the highest success rate of 91.4\% on \textbf{P3}. Since different instructions with the same meaning (e.g., \textit{``Put the block in the slider''} and \textit{``gently slide the small red block into the slider compartment''}) can resolve to equivalent value maps when grounded against the scene, this result shows that external guidance is more effective in such cases.

Scene-grounded underspecification (\textbf{P4}) leads to the largest differences between language allocations. 3DDA \textbf{Base} has a 16.3\% success rate and \textsc{LangSteer} with distillation recovers an average of 74.0\% on the same instructions, a \textbf{57.7-point margin}. For \textsc{$\pi_{0.5}$}, the largest margin in success rate is also between \textbf{Base} and \textsc{LangSteer} with distillation on \textbf{P4}. These results support conditioning the policy on the distilled instruction and supplying scene-specific intent through external guidance.

\vspace{-0.5em}
\subsection{Steering Representations for Scene-Grounded Preferences}
\label{sec:isaac}
\noindent\textbf{Evaluation Setup.}
To answer \textbf{Q2}, we next examine how the steering representation can satisfy spatial and rotational preferences and resolve requests whose intended execution depends on the scene context and geometry.

Our central comparison is with VLS~\cite{vls}, which generates differentiable reward programs anchored to scene keypoints. \textsc{LangSteer} instead constructs dense 3D affordance and avoidance maps together with orientation targets. We also consider naively ``steering'' via native language conditioning, where the base 3DDA and $\pi_{0.5}$ policies use CLIP-style and VLM-based language embeddings, respectively. We evaluate these steering approaches across six tasks in NVIDIA Isaac Sim~\cite{NVIDIA_Isaac_Sim} with a Franka Panda arm, comparing 3DDA with \textsc{LangSteer}, 3DDA with VLS, unsteered 3DDA, and \textsc{$\pi_{0.5}$}.

Both 3DDA and \textsc{$\pi_{0.5}$} are trained with task-level language annotations, such as \textit{``put away the wine glass''} and \textit{``place the bowl''} that identify the task while leaving execution preference unspecified. Within each scene, \textsc{LangSteer}, VLS, and Base share one 3DDA checkpoint. At evaluation, all four methods receive the same instruction through their native language interfaces, without instruction distillation. We adapt VLS's released prompting strategy; VLS combines reward-gradient guidance with RBF proposal repulsion and Feynman--Kac resampling, whereas \textsc{LangSteer} applies the value-map update in Eq.~\ref{eq:guided_noise}. The success reported in Table~\ref{tab:isaac_row} requires both task completion and preference satisfaction.

\noindent\textbf{Tasks.} Our tasks (Tab.~\ref{tab:isaac_row}) are divided by whether the instruction states the person's intent (explicit) or the robot must infer it from the scene (implicit). The \textit{explicit-intent} tasks test goal-based steering with dense positional maps. \textbf{Bowl placement} names one of four regions relative to the cutting board, and \textbf{Mug placement} names one of three shelf regions. The \textit{implicit-intent} tasks add one representational requirement at a time for a total of 4 tasks ordered by complexity. In the \textbf{laptop kitting} scenario, the robot is given a scene with 2 laptop packages and must infer which package needs a charging cable to complete the set. \textbf{Toolboard alignment} leaves the required tool orientation to be inferred from the tools already on the board. \textbf{Stovetop avoidance} asks the robot not to pass over the lit burner; identifying that burner from the scene determines the avoidance volume. Finally, \textbf{Wine racking} requires the robot to infer from shelf clutter whether the glass belongs upright on the shelf or inverted in the rack. The rack execution is the most compositional case: its mode requires both a positional affordance map and a compatible rotation target.

\noindent\textbf{Results.} \underline{\textit{Explicit goals.}} VLS performs well when a preference can be grounded to a scene keypoint. It achieves 21/30 on \textbf{Mug placement} compared with 28/30 for \textsc{LangSteer}, and its successes cover all three shelf regions. Base 3DDA and $\pi_{0.5}$ succeed only in the center condition. \textbf{Bowl} exposes the limitation of representing a goal region relative to a single keypoint. VLS achieves 14/40 overall and 0/10 in both the left and right conditions. In the inspected failures, its reward offsets the cutting-board center but leaves the target suspended above the table, so the robot approaches without setting down the bowl. \textsc{LangSteer} constructs the requested region on the supporting table and achieves 37/40. Dense positional maps can therefore encode both the relation and the geometry of a valid placement surface.

\noindent\underline{\textit{Scene-grounded goals.}} \textbf{Laptop kitting} tests the same positional guidance when the destination is implicit. Both composers identify the laptop missing its charger: VLS reaches 17/20 and \textsc{LangSteer} reaches 19/20. Both steering methods recover the right-side execution that unsteered 3DDA misses, with 9/10 successes each compared with 0/10.

\noindent\underline{\textit{Scene-grounded rotations.}} \textbf{Toolboard alignment} makes the implicit preference rotational. Both methods achieve 8/10 when the required tool orientation matches the policy's vertical mode. When the other tools imply the rotated orientation, \textsc{LangSteer}'s rotation target recovers 10/10 trials, while VLS, unsteered 3DDA, and \textsc{$\pi_{0.5}$} each achieve 0/10. This shows that locating the correct board region alone does not specify which orientation mode the policy should execute.

\noindent\underline{\textit{Scene-grounded path constraints.}} \textbf{Stovetop avoidance} requires guidance along the trajectory rather than only at its endpoint. \textsc{LangSteer} represents the volume above the active burner in $\mathcal{V}_-$ and succeeds in 39/40 trials. The evaluated VLS interface has no equivalent mechanism for generating a volumetric avoidance constraint and reaches 16/40.

\noindent\underline{\textit{Composed position and rotation.}} \textbf{Wine racking} is the final, most constrained setting. The scene determines whether the glass should be placed upright on the shelf or inverted in the rack, and the latter mode couples rack location with inverted end-effector orientation. In the inspected rack trials, VLS selects the appropriate positional keypoint but does not elicit the inverted mode. \textsc{LangSteer} composes the positional map with a rotation target, reaching 6/10 on rack placement versus 0/10 for VLS and both unsteered policies. On shelf placement, it achieves 8/10 compared with 3/10 for VLS. Across both conditions, the totals are 14/20 and 3/20, respectively, showing that \textsc{LangSteer} effectively grounds spatial and scene-dependent preferences.

\subsection{Real-World Evaluation}
\begin{figure}[H]
    \centering
    \includegraphics[width=\linewidth]{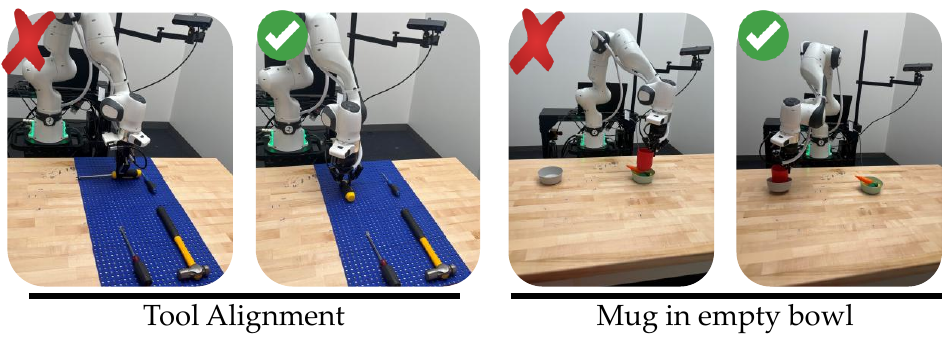}
    \vspace{-2em}
    \caption{Real-world evaluation of \textsc{LangSteer} for tool alignment and bowl placement. We visualize correct and incorrect mode selection.}
    \label{fig:hardware}
\end{figure}

\noindent\textbf{Evaluation Setup.}
To answer \textbf{Q3}, we evaluate \textsc{LangSteer} on a Franka manipulator using a third-person ZED camera for perception. We use SAM3 \cite{sam3} to extract object bounding boxes and a VLM to synthesize a workspace value map conditioned on the task description. We consider two tasks shown in Fig.~\ref{fig:hardware}: 
(1) \textit{``put away the tool,''} which requires inferring the preferred tool-alignment orientation; and 
(2) \textit{``put the mug in the empty bowl,''} which requires identifying the occupied bowl and steering the policy to the other bowl.
\vspace{-2em}
\vspace{-1.75em}
\begin{table}[H]
\centering
\vspace{-0.5em}
\caption{Real-world task success rates with LangSteer}
\vspace{-1em}
\label{tab:real_world}
\footnotesize
\setlength{\tabcolsep}{3pt}
\renewcommand{\arraystretch}{1.08}
\begin{tabular}{@{}lrrr@{}}
\toprule
\textbf{Task / condition} & \textbf{Mode Sel.} & \textbf{Success} & \textbf{Exec. Fail.} \\
\midrule
\addlinespace[2pt]
\textbf{Bowl placement} & & & \\
\quad 3DDA             & 10/20 & 7/20 & 3/20 \\
\quad 3DDA + LangSteer & \textbf{20/20} & \textbf{16/20} & 4/20 \\
\addlinespace[3pt]
\textbf{Tool alignment} & & & \\
\quad 3DDA             & 10/20 & 10/20 & 0/20 \\
\quad 3DDA + LangSteer & \textbf{20/20} & \textbf{18/20} & 2/20 \\
\bottomrule
\end{tabular}
\end{table}
\vspace{-0.5em}

\noindent\textbf{Results.} Table \ref{tab:real_world} demonstrates that \textsc{LangSteer} transfers effectively to real hardware and enables task-relevant mode selection that the unsteered 3DDA policy fails to capture. Across both tasks, \textsc{LangSteer} correctly identifies the appropriate execution mode in all 20 trials, compared to only 10/20 trials with 3DDA alone due to mode collapse (as seen in Section \ref{sec:isaac}). This improved mode selection translates to substantially higher task success, increasing completion from 35\% to 80\% for bowl placement and from 50\% to 90\% for tool alignment. Note that 3DDA+\textsc{LangSteer} had 100\% mode selection in both tasks; however, execution failures with the underlying policy, such as objects slipping out or premature releases, caused occasional execution failures. These results suggest that language-guided steering can recover task-specific preferences and intent that are not represented by the unsteered policy, while remaining effective under real-world perception and execution.

\noindent\textbf{Qualitative Evaluation.} We additionally deploy \textsc{LangSteer} on the more complex wine racking task shown in Fig.~\ref{fig:teaser}. By leveraging both rotation and positional steering, we can control the base policy to put away the wine glass in the desired mode while preserving the underlying dexterity and corrective maneuvers. 

\vspace{-0.25em}
\section{CONCLUSIONS}
\label{sec:conclusion}
\vspace{-0.25em}
\textsc{LangSteer} separates semantic interpretation from motion generation by lifting each instruction into a set of 3D value maps over the scene and steering a frozen visuomotor policy through the gradient of the value maps. The framework doesn't modify the policy's parameters or native language interface, and supplies an explicit, inspectable spatial structure that the composer recomputes against each new scene. On CALVIN, value maps grounded in detected objects preserve task success under systematic phrasing perturbations. Across the six Isaac scenes, \textsc{LangSteer} has a 91\% success rate in satisfying spatial preferences, compared to the next-highest success rate 46\% for VLS.

\textbf{Limitations.} \textsc{LangSteer}'s performance is ultimately bounded by the base policy's existing modes: if the person wants a behavior not covered in training, steering won't be able to generate that. Stage switching is a second limitation: we trigger transitions between contact-rich stages with a grasp gate and a proximity heuristic, which is not a principled solution to deciding when we are in a valid starting state to begin the next skill. Additionally, the composer's value maps ground only as accurately as the bounding boxes it receives and the code the VLM generates, so perception errors and hallucinations can propagate into mode selection. Finally, our preliminary distillation technique uses templated language based on the object/action of interest at each stage, which can degrade performance on well-specified language (as seen in Section \ref{sec:calvin}); future work will explore distillation techniques that avoid this trade-off.

\vspace{-0.6em}
\bibliographystyle{IEEEtran}
\bibliography{references}

\end{document}